\documentclass[10pt,twocolumn,letterpaper]{article}

\usepackage[pagenumbers]{cvpr}      %

\usepackage{graphicx}

\usepackage{booktabs}
\usepackage{multirow}
\usepackage{amsmath,amssymb}
\usepackage[table,dvipsnames]{xcolor}

\definecolor{cyan}{RGB}{245,230,240}
\definecolor{navyblue}{rgb}{0.0,0.0,0.5}

\usepackage{adjustbox}
\usepackage{pifont}
\usepackage{makecell}
\usepackage{dsfont}
\usepackage{tabularx}
\usepackage{array}
\usepackage{soul}

\definecolor{GroupGray}{RGB}{244,247,249}
\definecolor{OursBlue}{RGB}{234,244,250}

\newcommand{\OurModel}{MoVE-MLLM}

\usepackage{siunitx}
\usepackage{colortbl}

\definecolor{ablfull}{HTML}{EAF2FA}
\definecolor{ablmuted}{HTML}{697582}
\definecolor{ablremoved}{HTML}{A14D36}

\newcolumntype{Z}[1]{%
  >{\hsize=#1\hsize
    \linewidth=\hsize
    \centering\arraybackslash}X%
}

\definecolor{cvprblue}{rgb}{0.21,0.49,0.74}
\usepackage[pagebackref,breaklinks,colorlinks,allcolors=cvprblue]{hyperref}

\def\confName{CVPR}
\def\confYear{2027}

\title{Adaptive Spatial Reasoning with Evolving Visual Expert Selection}

\author{
Yu Cheng\thanks{Equal contribution.}
\quad
Zhipeng Du\footnotemark[1]
\quad
Hakan Bilen\\[4pt]
\small University of Edinburgh\\[2pt]
{\small \url{https://move-mllm.github.io/}}
}

\usepackage[capitalize,noabbrev]{cleveref}

\begin{document}
\maketitle
\begin{abstract}
Geometric priors from pretrained 3D reconstruction models have become a common way to improve 3D spatial understanding {and reasoning} in multimodal large language models (MLLMs). However, different spatial tasks may benefit from {distinct} visual priors, suggesting the need for adaptive selection and integration of complementary representations rather than relying primarily on geometry alone. To this end, we introduce MoVE-MLLM, a mixture-of-visual-experts framework that adaptively selects and integrates complementary pretrained representations spanning semantic, object-centric, temporal, generative, and geometric priors. A language-guided hierarchical router conditions on the evolving reasoning states to select relevant experts across layers while preserving their spatial structure during fusion. Experiments on 3D scene understanding and spatial reasoning benchmarks reveal distinct preferences for visual experts across tasks and demonstrate the benefits of adaptive expert selection. Notably, our 3B model outperforms larger 7B geometry-enhanced baselines on 3D detection and grounding.
\end{abstract}    
\section{Introduction}

3D Spatial understanding and reasoning are fundamental to embodied systems. 
{MLLMs~\cite{li2023blip2,alayrac2022flamingo,liu2023visual,bai2025qwen3}}
provide a flexible interface for combining visual perception with language reasoning, but their spatial capabilities depend strongly on the visual representations supplied to the language model. Recent 3D-aware MLLMs~\cite{hong20233d,ma2022sqa3d,zhu2024llava,huang2024chat} improve geometric awareness by processing explicit 3D inputs with dedicated encoders~\cite{hong20233d,chen2024ll3da} or incorporating geometry representations extracted by large reconstruction models~\cite{wang2025vggt,wang2025cut3r}. 

\begin{figure*}
    
    \centering
    \includegraphics[width=0.95\textwidth]{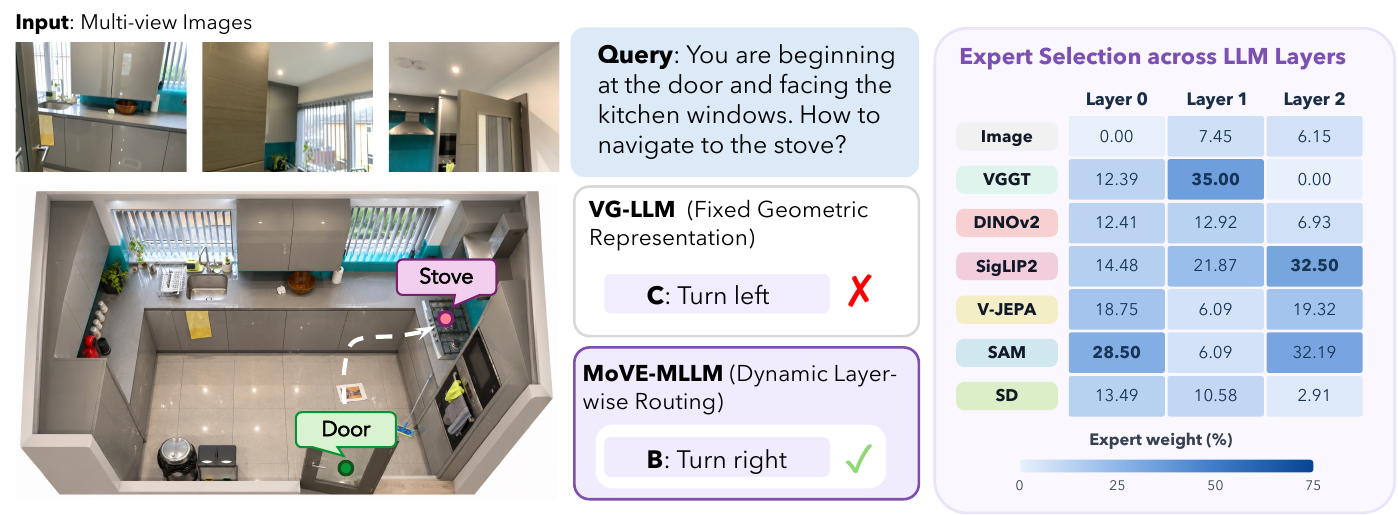}
    \vspace{-0.3cm}
    \caption{\textbf{Adaptive visual expert selection for spatial reasoning.} 
    Given multi-view images and a navigation query, VG-LLM~\cite{zheng2025vgllm}, which incorporates geometric features into an MLLM, incorrectly predicts ``turn left'', whereas our MoVE-MLLM correctly answers ``turn right''. Our method adaptively selects and integrates complementary visual experts based on evolving LLM hidden states. The expert weights (right) illustrate how the selection of semantic, object-centric, temporal, generative, and geometric representations varies across LLM layers.
    }
    \label{fig:teaser}
    \vspace{-0.3cm}
    
\end{figure*}

{However, these methods rely on predefined geometry-oriented representations~\cite{zheng2025vgllm,zhang2026spatialstack}, without adaptively selecting complementary visual features that may benefit different spatial tasks.
For instance, metric tasks such as depth estimation and 3D localization rely on geometry-aware representations, whereas recognition, referring expressions, and relational reasoning benefit from semantic and object-centric features. Temporal and generative representations further provide cues for correspondence, tracking, and viewpoint changes. As illustrated in \Cref{fig:teaser}, our experiment shows that complex spatial queries may require combining such complementary priors to reason.}
This raises a central question: \emph{Should spatial MLLMs rely on fixed visual representations, or adaptively select complementary visual priors based on the query?}

A straightforward way to exploit multiple visual priors is to concatenate the tokens produced by different encoders and feed them jointly to the language model, as in Eagle~\cite{shi2025eagle}. 
Other multi-encoder MLLMs, such as Cambrian-1~\cite{tong2024cambrian}, use structured cross-attention to repeatedly integrate features from a fixed set of visual encoders. 
Although these approaches provide access to complementary visual information, they integrate features from a predetermined set of encoders without explicitly selecting the most relevant representations for each query.
Moreover, concatenation increases the visual-token sequence length, while dense fusion processes representations that may contribute little to a particular query. 
Mixture-of-experts approaches provide a more selective alternative by routing each input to a subset of experts~\cite{shazeer2017outrageously,lepikhin2021gshard,fedus2022switch}.
Most closely, MoVA~\cite{zong2024mova} selects visual experts based on the input image and query, followed by adaptive fusion of their representations.
However, the selected expert subset remains fixed during subsequent language processing.
For complex spatial queries involving interdependent semantic and geometric reasoning, the relevance of visual evidence may depend on intermediate representations of the scene and query that are unavailable during initial expert selection.

We introduce \OurModel, a multimodal framework that enables an LLM to selectively incorporate features from heterogeneous pretrained visual backbones at multiple layers. Rather than relying on a fixed set of visual representations, \OurModel adaptively selects and injects complementary visual features into the LLM as its hidden states evolve. Specifically, features extracted by different visual backbones are first aligned through lightweight expert-specific adapters. At selected LLM layers, a language-guided sparse router uses the current hidden states to select and fuse a subset of visual experts. The fused features are then injected into the visual-token hidden states, with a learnable gate controlling their contribution. This layer-wise mechanism allows the LLM to selectively draw on different visual representations throughout its processing, without increasing the visual-token sequence length. As illustrated in \Cref{fig:teaser}, \OurModel selects different visual experts across LLM layers and correctly answers a complex spatial query where a geometry-focused baseline fails. Extensive experiments across five benchmarks demonstrate the effectiveness of \OurModel in 3D scene understanding and spatial reasoning using only multi-view RGB inputs. Notably, with a 3B language backbone, \OurModel outperforms larger 7B geometry-enhanced baselines on key metrics of EmbodiedScan~\cite{wang2024embodiedscan}, ScanRefer~\cite{chen2020scanrefer}, and Scan2Cap~\cite{scan2cap}, highlighting the importance of enriching visual representations rather than solely scaling the language backbone. Routing analyses further reveal task- and layer-dependent preferences for complementary visual experts.

In summary, our contributions are three-fold:
\begin{itemize}
    \item We introduce \OurModel, a multimodal framework that enables adaptive selection of complementary visual priors based on evolving LLM representations, rather than relying on a fixed set of visual experts throughout language processing.
    \item We develop a sparse visual integration mechanism combining expert-specific adapters, language-conditioned layer-wise routing, and gated feature injection, enabling heterogeneous visual representations to be selectively incorporated at different LLM depths without increasing the visual-token sequence length.
    \item Experiments across five 3D grounding and spatial reasoning benchmarks demonstrate consistent improvements over size-matched geometry-enhanced baselines, while ablations and routing analyses validate the benefits of heterogeneous experts and adaptive layer-wise selection.
\end{itemize}

\section{Related Works}

\noindent\textbf{Spatial Understanding and Reasoning in MLLMs}.
Understanding 3D scenes is essential for embodied interaction~\cite{hong20233d,huang2023embodied} and scene-level reasoning~\cite{ma2022sqa3d,chen2024ll3da,huang2024chat}. Early 3D MLLMs geometrically ground language models using explicit point clouds or meshes~\cite{hong20233d,chen2024ll3da,huang2024chat,zhu2024llava}, but accurate 3D data is costly and difficult to scale to open-world settings. Recent methods instead derive spatial representations from images or videos~\cite{zheng2025vgllm,fan2025vlm3r,zhang2026flatland}: VG-LLM~\cite{zheng2025vgllm} fuses VGGT~\cite{wang2025vggt} geometry features with conventional visual tokens, while VLM-3R~\cite{fan2025vlm3r} uses CUT3R~\cite{wang2025cut3r} to extract metric-scale scene and camera representations. Although these methods demonstrate the value of spatial priors, they largely treat 3D geometry as the primary prior. 
Our work instead adaptively integrates heterogeneous semantic, object-centric, temporal, generative, and geometric priors.

\noindent\textbf{Visual Encoders in MLLMs}. 
Visual encoders are pretrained with diverse objectives, including contrastive vision-language alignment~\cite{radford2021clip,tschannen2025siglip2}, video prediction~\cite{bardes2023v,DBLP:journals/corr/abs-2311-15127}, and 3D reconstruction~\cite{wang2025vggt,wang2025cut3r}.
Existing multi-encoder MLLMs broaden visual coverage by densely integrating a fixed set of encoders, without explicitly identifying which are relevant to each query or reasoning stage. Cambrian-1~\cite{tong2024cambrian} repeatedly integrates multi-encoder features through spatially structured cross-attention, preserving high-resolution information while reducing visual tokens. Eagle~\cite{shi2025eagle} systematically studies encoder combinations and fusion strategies, ultimately using channel-wise concatenation of fixed complementary encoders. In both methods, all selected encoders contribute densely to a shared visual representation. In contrast, MoVE-MLLM sparsely selects heterogeneous pretrained visual experts conditioned on each query and repeats this selection across LLM layers using evolving language hidden states. Thus, expert selection and contribution vary across inputs, tasks, and reasoning depths, while only a small subset is activated at each injection layer.

\begin{figure*}
    \centering
    \includegraphics[width=0.9\textwidth]{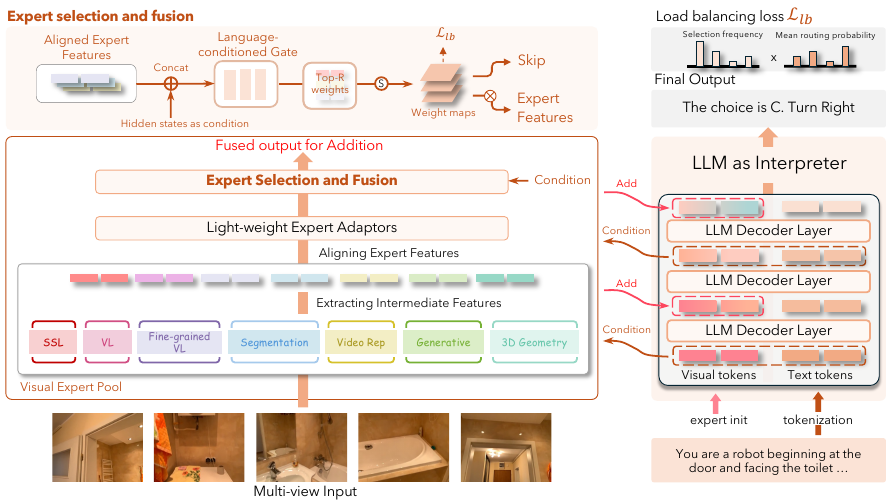}
    \vspace{-5px}
    \caption{Overview of MoVE-MLLM. A heterogeneous visual expert pool extracts complementary visual representations, which are aligned through lightweight adapters. At selected LLM layers, language-guided sparse routing selects and fuses the top-$R$ experts, while an injection gate controls their contribution to the visual-token states. An auxiliary load-balancing loss encourages balanced expert utilization.}
    \vspace{-15px}
    \label{fig:overview}
\end{figure*}

\noindent\textbf{Mixture of Experts.}
Mixture-of-Experts (MoE) models use a learned router to assign inputs to specialized expert networks~\cite{jacobs1991adaptive,jordan1994hierarchical}. Modern sparse MoEs activate only a subset of experts and employ load-balancing objectives to encourage efficient and balanced utilization~\cite{shazeer2017outrageously,lepikhin2021gshard,fedus2022switch}. This paradigm has been extended to vision and multimodal models~\cite{riquelme2021scaling,mustafa2022multimodal,lin2024moellava}. Most closely, MoVA~\cite{zong2024mova} routes each input to heterogeneous pretrained vision encoders before answer generation. In contrast, we perform sparse routing from the evolving LLM hidden state at multiple layers, allowing visual-expert selection to adapt throughout reasoning.

\section{Method}
\label{sec:method}

\subsection{Overview}
Given an RGB sequence $\mathcal{I}=\{I_i\}_{i=1}^{M}$ and a textual query $Q$, we learn an MLLM to predict correct answers, which can be either a textual response for spatial reasoning or a structured spatial prediction such as coordinates or bounding boxes. 
We investigate how heterogeneous visual priors contribute to different spatial tasks and whether their relevance varies across queries and scenes. 
As shown in \Cref{fig:overview}, we construct a diverse pool of pretrained visual experts and introduce a language-guided sparse expert-selection module (\Cref{sec:selection}) to enable the LLM to dynamically identify the most relevant visual representations for each query and scene~(\Cref{sec:LLMInt}).
An auxiliary load-balancing objective~(\Cref{sec:loss}) is designed to prevent the routing network from collapsing onto a small subset of experts and encourages balanced expert utilization across each training batch. 
This formulation enables the MLLM to adaptively combine complementary priors while providing an interpretable basis for analyzing which visual representations are most useful across different spatial reasoning and prediction tasks.

\subsection{Expert Selection and Fusion}
\label{sec:selection}

\noindent\textbf{Visual Expert Pool}.
As spatial understanding and reasoning require a wide range of visual capabilities, 
we include a diverse set of vision encoders spanning different pretraining objectives, as candidates for producing the visual tokens $\mathcal{V}$: (i) DINOv2~\cite{oquab2024dinov2}, a self-supervised vision model; (ii) SigLip2~\cite{tschannen2025siglip2}, a vision-language model with fine-grained text alignment; (iii) SAM~\cite{Kirillov2023SegmentA, DBLP:conf/iclr/RaviGHHR0KRRGMP25}, a fine-grained segmentation model; (iv) V-JEPA~\cite{bardes2023v}, a video representation model trained with a predictive objective; 
{Stable Diffusion 2.1~\cite{DBLP:journals/corr/abs-2311-15127}: a generative model}; (vi) VGGT~\cite{wang2025vggt}, a 3D reconstruction model {and also the native Qwen2.5-VL visual encoder~\cite{qwen2_5_vl}}. 
These enable the LLM to dynamically select task-relevant representations rather than rely on a fixed feature space.

\noindent\textbf{Visual Expert Projection}. 
{To align the channel dimensions of features in $\mathcal{V}$, we use expert-specific adapters to map their features into a common hidden dimension before incorporating them into the LLM. 
For visual features $E_k(\mathcal{I})$ extracted from a set of intermediate layers $L_k$ of the $k$-th expert \(E_k\), the layer-wise projection on layer $\ell \in L_k$ is defined as:}
\begin{equation}
    \mathbf{F}_k^{(\ell)} = \mathrm{Adapter}_k^{(\ell)}\!\big(E_k^{(\ell)}(\mathcal{I})\big) \in \mathbb{R}^{M \times N_v \times d}
    \label{eq:exproj}
\end{equation}
where 
\(N_v\) is the number of projected visual tokens for each image, and \(d\) is the target hidden dimension. {For each visual expert and the LLM, we uniformly sample the same number of intermediate layers, with layer indices varying across models. Features extracted from the selected expert layers are then injected into the corresponding selected LLM layers in their relative order.}

\noindent\textbf{Language-Guided Expert Routing.}
Given the aligned expert features $\mathbf{F}_{k}^{(\ell)}$, a language-guided router selects and fuses the top-$R$ visual experts for each input image at target LLM layer $\ell$. The router jointly conditions on the current LLM context and an image-level representation of each expert, while independent routers across target layers allow expert preferences to vary with LLM depth.

Because the visual experts may exhibit different feature distributions, we first apply expert-specific layer normalization:
{\small
\begin{equation}
    \overline{\mathbf{F}}_{n,k}^{(\ell)}
    =
    \mathrm{LN}_{k}^{(\ell)}
    \left(
        \mathbf{F}_{n,k}^{(\ell)}
    \right),
    \label{eq:expert_normalization}
\end{equation}
}
and spatially mean-pool the normalized features over the $N_v$ visual tokens to obtain an image-level representation $\mathbf{f}_{k}^{(\ell)}\in\mathbb{R}^{d}$ for each expert. We summarize the current LLM context using masked mean pooling:
\begin{equation}
    \mathbf{h}_{\mathrm{ctx}}^{(\ell)}
    =
    \frac{
        \sum_{t=1}^{L}
        m_t\mathbf{H}_{t}^{(\ell)}
    }{
        \sum_{t=1}^{L}m_t+\epsilon
    }
    \in\mathbb{R}^{d}
    \label{eq:context_pooling}
\end{equation}
where $\mathbf{H}^{(\ell)}\in\mathbb{R}^{L\times d}$ denotes the layer-$\ell$ hidden states and $m_t$ selects valid conditioning positions. Answer tokens are excluded during training, and the resulting context representation is shared across all images in the input sequence.

For each expert, a language-guided scoring network jointly considers
the current reasoning context and the pooled expert representation to
predict an expert-specific relevance logit:
\begin{equation}
    g_{k}^{(\ell)}
    =
    \mathrm{Score}^{(\ell)}
    \left(
        \left[
            \mathbf{h}_{\mathrm{ctx}}^{(\ell)};
            \mathbf{f}_{k}^{(\ell)}
        \right]
    \right)
    \label{eq:expert_logit}
\end{equation}
where $[\cdot\,;\cdot]$ denotes feature concatenation and
$g_{k}^{(\ell)}\in\mathbb{R}$ measures the relevance of expert $k$
under the current reasoning context. The scoring network is shared across the $K$ experts within the same target layer, while different target layers use independent parameters. The resulting logits are collected into an image-level routing vector $\mathbf{g}^{(\ell)}
=[g_{1}^{(\ell)},\ldots,g_{K}^{(\ell)}]\in\mathbb{R}^{K}$,
subsequently used for sparse expert selection and fusion.

\noindent\textbf{Sparse Gating and Fusion.} 
Given the expert relevance logits
$\mathbf{g}^{(\ell)}
=[g_{1}^{(\ell)},\ldots,g_{K}^{(\ell)}]$
predicted by the language-guided scoring network, we apply softmax-based top-$R$ routing to select a sparse subset of visual experts. We first compute a dense routing distribution over all $K$ experts:
\begin{equation}
    p_{k}^{(\ell)}
    =
    \frac{
        \exp\left(g_{k}^{(\ell)}\right)
    }{
        \sum_{j=1}^{K}
        \exp\left(g_{j}^{(\ell)}\right)
    }
    \label{eq:dense_routing}
\end{equation}
Let $\mathcal{S}^{(\ell)}
=\operatorname{Top-R}(\mathbf{g}^{(\ell)},R)$
denote the indices of the $R$ experts with the largest routing logits.
We retain only these experts and renormalize their probabilities:
\begin{equation}
    \alpha_{k}^{(\ell)}
    =
    \frac{
        p_{k}^{(\ell)}
        \mathds{1}
        \left[k\in\mathcal{S}^{(\ell)}\right]
    }{
        \sum_{j\in\mathcal{S}^{(\ell)}}
        p_{j}^{(\ell)}
    }
    \label{eq:sparse_routing}
\end{equation}
Consequently, each image is routed to only $R$ of the $K$ visual
experts yielding a sparse and computationally efficient fusion mechanism.

The routing weights are computed from the language-guided relevance
logits, while fusion is performed over the normalized aligned expert
features $\overline{\mathbf{F}}$. This preserves the token-level visual
information produced by each expert while making expert selection
dependent on the current language reasoning context:
\begin{equation}
    \widetilde{\mathbf{z}}_{n}^{(\ell)}
    =
    \sum_{j\in\mathcal{S}^{(\ell)}}
    \alpha_{j}^{(\ell)}
    \overline{\mathbf{F}}_{n,j}^{(\ell)}
    \label{eq:expert_fusion}
\end{equation}
Finally, we normalize the fused representation before injecting it into the language model:
\begin{equation}
    \mathbf{z}_{n}^{(\ell)}
    =
    \mathrm{LN}_{\mathrm{out}}^{(\ell)}
    \left(
        \widetilde{\mathbf{z}}_{n}^{(\ell)}
    \right)
    \label{eq:fused_normalization}
\end{equation}

\subsection{LLM as Visual Expert Interpreter}
\label{sec:LLMInt}
{We then equip LLM with the proposed expert selection and fusion module to transform it into a visual expert interpreter.
Specifically, we apply the module at a set of target LLM decoder layers ${L}_{\mathrm{tgt}}$. In our implementation, we use three target layers, ${L}_{\mathrm{tgt}}={0,1,2}$. At each target layer $\ell \in L_{\mathrm{tgt}}$, the layer-wise router uses the current LLM hidden states as the language context to select and fuse the corresponding layer-wise expert features. The independent routing module allows the LLM to analyze the importance of different layers of expert features at different LLM stages.}

Let $\mathbf{H}^{(l)} \in \mathbb{R}^{M \times L \times d}$ denote the hidden states of decoder layer $l$ and 
let $\mathbf{H}^{(l)}_{\mathrm{vis}}$ denote the states at the visual token positions. The routing module produces a fused expert representation $\mathbf{Z}^{(l)} \in \mathbb{R}^{M \times N_v \times d}$.
{To adaptively control the contribution of the fused expert
features, we introduce a lightweight skip gate conditioned
on the language context:
\begin{equation}
    \alpha^{(l)} =
    1 - \sigma\left(
        \mathrm{MLP}_{\mathrm{skip}}^{(l)}
        (\mathbf{h}_{\mathrm{ctx}}^{(l)})
    \right)
\end{equation}
where $\alpha^{(l)}$ is a scalar controlling the
injection strength at target layer $l$.}
{The gated expert features are then added to the corresponding visual-token states:
\begin{equation}
    \mathbf{H}_{\mathrm{vis}}^{(l)\prime}
    =
    \mathbf{H}_{\mathrm{vis}}^{(l)}
    +
    \alpha^{(l)}\mathbf{Z}^{(l)},
    \qquad l \in \mathcal{L}_{\mathrm{tgt}}
\end{equation}
The predicted injection strength $\alpha$ is shared across all frames and visual tokens within each example, and the updated hidden states are passed to subsequent decoder layers.}

\subsection{Training}
\label{sec:loss}
Sparse routing can collapse to a small subset of experts because frequently selected experts provide stronger optimization signals to their adapters and routing pathways, creating a self-reinforcing preference that leaves other potentially useful experts underutilized.
We therefore encourage balanced expert utilization across each training batch $B$. For expert $j$, we define its selection frequency $f_j$ and average routing probability $\bar{p}_j$ as
\begin{equation}
\scalebox{0.9}{$
\displaystyle
\begin{aligned}
f_k &=
\frac{1}{RBMN_v}
\sum_{m=1}^{BM}\sum_{n=1}^{N_v}
\mathds{1}[k \in \mathcal{S}^{\ell}], \\
\bar{p}_k &=
\frac{1}{BMN_v}
\sum_{m=1}^{BM}\sum_{n=1}^{N_v}
p_{m,n,k}.
\end{aligned}
$}
\end{equation}

We train \OurModel~using the autoregressive language modeling loss $\mathcal{L}_{\mathrm{reg}}$ and a load-balancing loss $\mathcal{L}_{\mathrm{bal}}$ that discourages routing collapse and promotes expert diversity:
\begin{equation}
    \mathcal{L} = \mathcal{L}_{\mathrm{reg}} + \lambda_{\mathrm{bal}}\mathcal{L}_{\mathrm{bal}},
    \quad
    \mathcal{L}_{\mathrm{bal}} = \sum_{k=1}^{K} f_k \bar{p}_k,
\end{equation}
where $\lambda_{\mathrm{bal}}$ controls the load-balancing weight. During training, the pretrained visual experts remain frozen, while the expert adapters, language-guided conditioning modules, gating networks, and LLM are optimized.

\section{Experiments}
We present implementation and training details in \Cref{subsec:impl}, followed by evaluations on 3D scene understanding (\Cref{subsec:understanding}) and spatial reasoning (\Cref{subsec:spatial_understanding}), key findings (\Cref{subsec:key_findings}), and ablation studies (\Cref{subsec:ablation}).

\subsection{Implementation and Training Details}
\label{subsec:impl}
We instantiate MoVE-MLLM with Qwen2.5-VL-3B~\cite{qwen2_5_vl} and a visual expert pool comprising its native encoder, DINOv2~\cite{oquab2024dinov2}, SigLIP~\cite{tschannen2025siglip2}, SAM~\cite{DBLP:conf/iclr/RaviGHHR0KRRGMP25}, V-JEPA~\cite{bardes2023v}, Stable Video Diffusion~\cite{DBLP:journals/corr/abs-2311-15127}, and VGGT-1B~\cite{wang2025vggt}. We freeze all expert encoders and optimize the adapters, sparse routers, injection gates, and LLM using next-token prediction and load-balancing objectives. The model is trained on 4 GPUs for one epoch with a global batch size of 16, further details are provided in the Appendix. The 3D scene understanding and spatial reasoning tasks are trained respectively.

\subsection{3D Scene Understanding}
\label{subsec:understanding}
\noindent\textbf{Settings.}
Following VG-LLM~\cite{zheng2025vgllm}, we evaluate MoVE-MLLM on multi-view 3D object detection using ScanNet~\cite{dai2017scannet}, visual grounding using
ScanRefer~\cite{chen2020scanrefer}, and dense captioning using Scan2Cap~\cite{scan2cap}. Given multi-view RGB observations, the model generates object categories and 3D bounding boxes for detection, localizes the referred 3D object for grounding, and describes a specified object for dense captioning. All three tasks are formulated as autoregressive text generation and follow the data splits and evaluation protocols of VG-LLM~\cite{zheng2025vgllm}.
\begin{table*}[t]
\centering
\scriptsize

\setlength{\tabcolsep}{2.8pt}
\renewcommand{\arraystretch}{1.04}
\setlength{\aboverulesep}{0.30ex}
\setlength{\belowrulesep}{0.40ex}
\setlength{\cmidrulesep}{0.30ex}
\setlength{\abovecaptionskip}{4pt}
\setlength{\belowcaptionskip}{0pt}

\begin{tabular*}{\textwidth}{
    @{\extracolsep{\fill}}
    l
    cccccccc
    ccc
    @{}
}
\toprule

\multirow{2}{*}{\textbf{Method}}
    & \multicolumn{8}{c}{\textbf{Selected Categories (F1)}}
    & \multicolumn{3}{c}{\textbf{20 Common Classes}} \\

\cmidrule(lr){2-9}
\cmidrule(lr){10-12}

    & chair
    & cabinet
    & table
    & bin
    & couch
    & bed
    & bathtub
    & toilet
    & $\mathrm{P}_{25}$
    & $\mathrm{R}_{25}$
    & $\mathrm{F1}_{25}$ \\

\midrule

\rowcolor{GroupGray}
\multicolumn{12}{c}{\textit{4-Frame Setting}} \\

Qwen2.5-VL-3B
    & 37.7
    & 10.2
    & 35.0
    & 23.1
    & 39.0
    & 64.8
    & 32.4
    & 68.8
    & 32.6
    & 27.9
    & 30.0 \\

Qwen2.5-VL-7B
    & 41.2
    & 11.6
    & 36.5
    & 30.2
    & 41.1
    & 68.2
    & 36.6
    & 68.7
    & 34.6
    & 31.0
    & 32.5 \\

VG-LLM (Qwen-3B)
    & 49.7
    & 13.1
    & 41.3
    & 39.2
    & 44.6
    & 71.2
    & 33.5
    & 83.4
    & 41.7
    & 35.7
    & 38.2 \\

VG-LLM (Qwen-7B)
    & 54.0
    & \textbf{17.1}
    & 46.5
    & 39.8
    & 47.0
    & 74.1
    & \textbf{42.1}
    & 82.5
    & 43.4
    & 39.6
    & 41.2 \\

\rowcolor{OursBlue}
\textbf{MoVE-MLLM (Qwen-3B)}
    & \textbf{63.9}
    & 16.5
    & \textbf{53.8}
    & \textbf{51.6}
    & \textbf{51.9}
    & \textbf{79.8}
    & 34.1
    & \textbf{89.0}
    & \textbf{47.0}
    & \textbf{46.0}
    & \textbf{46.2} \\

\midrule

\rowcolor{GroupGray}
\multicolumn{12}{c}{\textit{6-Frame Setting}} \\

Qwen2.5-VL-3B
    & 32.8
    & 7.8
    & 31.3
    & 20.9
    & 32.2
    & 58.8
    & 36.5
    & 66.1
    & 27.8
    & 24.1
    & 25.7 \\

Qwen2.5-VL-7B
    & 36.1
    & 10.6
    & 32.7
    & 25.0
    & 40.7
    & 64.6
    & 38.4
    & 68.6
    & 31.8
    & 28.0
    & 29.6 \\

VG-LLM (Qwen-3B)
    & 41.6
    & 12.4
    & 39.8
    & 33.1
    & 45.0
    & 70.2
    & 33.8
    & 80.6
    & 39.7
    & 34.0
    & 36.4 \\

VG-LLM (Qwen-7B)
    & 48.7
    & 17.9
    & 44.8
    & 38.5
    & 46.4
    & 75.8
    & 40.4
    & 83.2
    & 43.5
    & 38.7
    & 40.8 \\

\rowcolor{OursBlue}
\textbf{MoVE-MLLM (Qwen-3B)}
    & \textbf{58.4}
    & \textbf{28.5}
    & \textbf{61.4}
    & \textbf{49.0}
    & \textbf{65.9}
    & \textbf{89.4}
    & \textbf{89.1}
    & \textbf{87.6}
    & \textbf{54.7}
    & \textbf{51.7}
    & \textbf{52.9} \\

\bottomrule
\end{tabular*}

\caption{\textbf{Results for 3D video object detection on {ScanNet}.}
We report per-category F1, aggregate precision
($\mathrm{P}_{25}$), recall ($\mathrm{R}_{25}$), and F1
($\mathrm{F1}_{25}$) over 20 common classes at an IoU threshold of 0.25.
The best result in each setting is shown in
bold.
}
\vspace{-10px}
\label{tab:det}
\end{table*}
\subsubsection{Multi-view Object Detection}\label{subsubsection:multi_view_od}

\paragraph{Comparable methods.} We compare MoVE-MLLM with Qwen2.5-VL~\cite{qwen2_5_vl} and VG-LLM~\cite{zheng2025vgllm} under both 4-frame and 6-frame settings. Qwen2.5-VL serves as the base multimodal language model without explicit geometry or expert fusion, while VG-LLM represents a geometry-enhanced baseline that integrates 3D visual priors.

\noindent\textbf{Evaluation metrics}. Following VG-LLM~\cite{zheng2025vgllm}, we report category-level F1 scores and the mean precision, recall, and F1 score over 20 common object classes. {Each metric is computed independently for each class and equally averaged across classes.} These metrics evaluate both the model's ability to recognize object categories and its ability to localize objects from multi-view observations.

\noindent\textbf{Results}. As shown in \Cref{tab:det}, MoVE-MLLM consistently outperforms Qwen2.5-VL and VG-LLM under both 4-frame and 6-frame settings. The improvement demonstrates that adaptive selection from multiple visual experts provides stronger scene-level object understanding than relying solely on the original visual backbone or a single geometry-enhanced representation.

\subsubsection{3D Visual Grounding}

\paragraph{Comparable methods.}
We compare MoVE-MLLM with task-specific 3D grounding methods and general-purpose 3D MLLMs, including ScanRefer~\cite{chen2020scanrefer}, MVT~\cite{chen2021mvt}, ViL3DRel~\cite{chen2022vil3drel}, 3D-LLM~\cite{hong20233d}, Chat-3D v2~\cite{huang2023chatv2}, Grounded 3D-LLM~\cite{chen2024grounded3d}, ChatScene~\cite{huang2024chat}, LLaVA-3D~\cite{zhu2024llava}, and Video-3D LLM~\cite{zheng2025video3d}. These methods rely on explicit 3D inputs for visual grounding. We further compare with SPAR~\cite{zhang2026flatland} and VG-LLM~\cite{zheng2025vgllm}, which perform grounding from RGB observations without requiring explicit 3D inputs. For VG-LLM, we report both its Qwen2.5-VL-3B and Qwen2.5-VL-7B variants.

\noindent\textbf{Evaluation metrics}.
Following prior work~\cite{zheng2025vgllm}, we report grounding accuracy at 3D IoU thresholds of 0.25 and 0.5 (Acc@0.25 and Acc@0.5). A prediction is correct if its 3D IoU with the ground-truth box exceeds the threshold. Acc@0.25 measures target identification and coarse localization, while Acc@0.5 imposes stricter localization requirements.

\noindent\textbf{Results}.
As shown in \Cref{tab:ground}, MoVE-MLLM-3B achieves 49.4\% Acc@0.25 and 23.6\% Acc@0.5, obtaining the best performance among methods without explicit 3D inputs. It outperforms the size-matched VG-LLM-3B by +13.0 and +11.8 percentage points, respectively, and even surpasses VG-LLM-7B on both metrics. These results demonstrate that adaptive integration of complementary visual priors provides more effective cues for 3D visual grounding than a fixed geometry-enhanced representation.

\begin{table*}[htbp]
\centering
\fontsize{6.4pt}{6.9pt}\selectfont
\setlength{\tabcolsep}{1.8pt}
\setlength{\aboverulesep}{0.20ex}
\setlength{\belowrulesep}{0.30ex}
\setlength{\cmidrulesep}{0.20ex}
\setlength{\abovecaptionskip}{3pt}
\setlength{\belowcaptionskip}{0pt}

\begin{minipage}[t]{0.425\textwidth}
\centering
\textbf{(a) ScanRefer}
\vspace{2pt}

\renewcommand{\arraystretch}{1.0}

\begin{tabularx}{\linewidth}{
    @{}
    >{\raggedright\arraybackslash}X
    >{\centering\arraybackslash}p{0.10\linewidth}
    *{2}{>{\centering\arraybackslash}p{0.18\linewidth}}
    @{}
}
\toprule
\textbf{Model}\rule[-0.5ex]{0pt}{3ex}
    & \textbf{3D}
    & \textbf{Acc@0.25}
    & \textbf{Acc@0.5} \\
\midrule

\rowcolor{GroupGray}
\multicolumn{4}{c}{\textit{Explicit 3D Input}} \\

ScanRefer
    & \ding{51} & 37.3 & 24.3 \\
MVT
    & \ding{51} & 40.8 & 33.3 \\
ViL3DRel
    & \ding{51} & 47.9 & 37.7 \\
3D-LLM
    & \ding{51} & 30.3 & -- \\
Chat-3D v2
    & \ding{51} & 35.9 & 30.4 \\
Grounded 3D-LLM
    & \ding{51} & 47.9 & 44.1 \\
ChatScene
    & \ding{51} & 55.5 & 50.2 \\
LLaVA-3D
    & \ding{51} & 54.1 & 42.4 \\
Video-3D LLM
    & \ding{51} & \textbf{58.1} & \textbf{51.7} \\

\midrule
\rowcolor{GroupGray}
\multicolumn{4}{c}{\textit{RGB-only Input}} \\

SPAR
    & \ding{55} & 31.9 & 12.4 \\
VG-LLM (3B)
    & \ding{55} & 36.4 & 11.8 \\
VG-LLM (7B)
    & \ding{55} & 41.6 & 14.9 \\

\rowcolor{OursBlue}
\textbf{MoVE-MLLM (3B)}
    & \ding{55} & \textbf{49.4} & \textbf{23.6} \\

\bottomrule
\end{tabularx}
\end{minipage}
\hfill
\begin{minipage}[t]{0.555\textwidth}
\centering
\textbf{(b) Scan2Cap}
\vspace{2pt}

\renewcommand{\arraystretch}{0.94}

\begin{tabularx}{\linewidth}{
    @{}
    >{\raggedright\arraybackslash}X
    >{\centering\arraybackslash}p{0.08\linewidth}
    *{4}{>{\centering\arraybackslash}p{0.13\linewidth}}
    @{}
}
\toprule
\textbf{Model}\rule[-0.5ex]{0pt}{3ex}
    & \textbf{3D}
    & \textbf{C@0.5$\uparrow$}
    & \textbf{B-4@0.5$\uparrow$}
    & \textbf{M@0.5$\uparrow$}
    & \textbf{R@0.5$\uparrow$} \\
\midrule

\rowcolor{GroupGray}
\multicolumn{6}{c}{\textit{Explicit 3D Input}} \\

Scan2Cap
    & \ding{51} & 39.1 & 23.3 & 22.0 & 44.8 \\
3DJCG
    & \ding{51} & 49.5 & 51.0 & 24.2 & 50.8 \\
D3Net
    & \ding{51} & 62.6 & 35.7 & 25.7 & 53.9 \\
Vote2Cap-DETR
    & \ding{51} & 61.8 & 34.5 & 26.2 & 54.4 \\
LL3DA
    & \ding{51} & 65.2 & 36.8 & 26.0 & 55.0 \\
Chat-3D v2
    & \ding{51} & 63.9 & 31.8 & -- & -- \\
Grounded 3D-LLM
    & \ding{51} & 70.2 & 35.0 & -- & -- \\
LEO
    & \ding{51} & 72.4 & 38.2 & 27.9 & 58.1 \\
ChatScene
    & \ding{51} & 77.1 & 36.5 & -- & -- \\
LLaVA-3D
    & \ding{51} & 79.2
    & \textbf{41.1} & \textbf{30.2} & \textbf{63.4} \\
Video-3D LLM
    & \ding{51} & \textbf{80.0} & 40.2 & 28.5 & 61.7 \\

\midrule
\rowcolor{GroupGray}
\multicolumn{6}{c}{\textit{RGB-only Input}} \\

VG-LLM (3B)
    & \ding{55} & 78.6 & 40.9 & 28.6 & 62.4 \\
VG-LLM (7B)
    & \ding{55} & 80.0
    & \textbf{41.5} & \textbf{28.9} & \textbf{62.6} \\

\rowcolor{OursBlue}
\textbf{MoVE-MLLM (3B)}
    & \ding{55} & \textbf{82.8} & 41.1 & 28.8 & 62.5 \\

\bottomrule
\end{tabularx}
\end{minipage}

\caption{\textbf{Comparison on 3D scene understanding tasks.}
Results on (a) ScanRefer visual grounding and (b) Scan2Cap dense captioning.
C, B-4, M, and R denote CIDEr, BLEU-4, METEOR, and ROUGE-L,
respectively. \ding{51}/\ding{55} indicates whether explicit 3D input is
used. All VG-LLM and MoVE-MLLM variants use Qwen2.5-VL backbones. Best
results within each input setting are bolded.}
\label{tab:ground}

\vspace{-5px}
\end{table*}

\subsubsection{3D Dense Captioning}
\label{subsubsec:cap}

\paragraph{Comparable methods.}
We compare MoVE-MLLM with task-specific 3D dense captioning methods and general-purpose 3D MLLMs, including Scan2Cap~\cite{scan2cap}, 3DJCG~\cite{3djcg}, D3Net~\cite{d3net}, Vote2Cap-DETR~\cite{vote2cap-detr}, LL3DA~\cite{ll3da}, Chat-3D v2~\cite{huang2023chatv2}, Grounded 3D-LLM~\cite{chen2024grounded3d}, LEO~\cite{huang2023embodied}, ChatScene~\cite{huang2024chat}, LLaVA-3D~\cite{zhu2024llava}, and Video-3D LLM~\cite{zheng2025video3d}, which take explicit 3D inputs or scene representations as input to localize and describe target objects. We additionally compare with the Qwen2.5-VL-3B and Qwen2.5-VL-7B variants of VG-LLM~\cite{zheng2025vgllm}, which perform dense captioning directly from multi-view RGB observations.

\noindent\textbf{Evaluation metrics}.
Following prior work~\cite{zheng2025vgllm}, we evaluate localization-aware caption quality using CIDEr, BLEU-4, METEOR, and ROUGE-L at a 3D IoU threshold of 0.5, denoted as C@0.5, B-4@0.5, M@0.5, and R@0.5, respectively. These metrics jointly assess whether the model correctly localizes the target object and generates a description consistent with the reference captions.

\noindent\textbf{Results}.
As shown in \Cref{tab:ground}, MoVE-MLLM achieves a C@0.5 score of 82.8, obtaining the best result among the compared methods despite using only multi-view RGB inputs and a 3B language backbone. It improves over the size-matched VG-LLM-3B by +4.2 and even surpasses VG-LLM-7B by +2.8 on C@0.5. MoVE-MLLM also remains competitive on BLEU-4, METEOR, and ROUGE-L, achieving scores of 41.1, 28.8, and 62.5, respectively. These results show that adaptive visual expert integration preserves strong object-level language generation while avoiding the need for explicit 3D inputs.

\begin{table}[t]
    \centering
    \scriptsize
    \setlength{\tabcolsep}{1.8pt}
    \renewcommand{\arraystretch}{1.02}

    \resizebox{\columnwidth}{!}{
    \begin{tabular}{@{}l|c|cccccccc@{}}
    \toprule

    & &
    \rotatebox{30}{Obj. Count} &
    \rotatebox{30}{Abs. Dist.} &
    \rotatebox{30}{Obj. Size} &
    \rotatebox{30}{Room Size} &
    \rotatebox{30}{Rel. Dist.} &
    \rotatebox{30}{Rel. Dir.} &
    \rotatebox{30}{Route Plan} &
    \rotatebox{30}{Appr. Order} \\

    \textbf{Model}
        & \textbf{Avg.}
        & \multicolumn{4}{c}{
            \cellcolor{orange!10}\textbf{Numerical}}
        & \multicolumn{4}{c}{
            \cellcolor{yellow!10}\textbf{Multiple Choice}} \\
    \midrule

    \rowcolor{GroupGray}
    \multicolumn{10}{@{}l@{}}{
        \textit{\textbf{Open-source Models}}} \\

    InternVL2-8B
        & 34.6 & 23.1 & 28.7 & 48.2 & 39.8
        & 36.7 & 30.7 & 29.9 & 39.6 \\

    InternVL2-40B
        & 36.0 & 34.9 & 26.9 & 46.5 & 31.8
        & 42.1 & 32.2 & 34.0 & 39.6 \\

    LongVILA-8B
        & 21.6 & 29.1 & 9.1 & 16.7 & 0.0
        & 29.6 & 30.7 & 32.5 & 25.5 \\

    VILA-1.5-40B
        & 31.2 & 22.4 & 24.8 & 48.7 & 22.7
        & 40.5 & 25.7 & 31.5 & 32.9 \\

    LLaVA-NeXT-Video-72B
        & 40.9 & 48.9 & 22.8 & 57.4 & 35.3
        & 42.4 & 36.7 & 35.0 & \textbf{48.6} \\

    LLaVA-OneVision-72B
        & 40.2 & 43.5 & 23.9 & \textbf{57.6} & 37.5
        & 42.5 & 39.9 & 32.5 & 44.6 \\

    \midrule

    \rowcolor{GroupGray}
    \multicolumn{10}{@{}l@{}}{
        \textit{\textbf{Spatial-Enhanced Models}}} \\

    SAT-LLaVA-Video-7B
        & -- & -- & -- & -- & 47.3
        & 41.1 & 37.1 & \textbf{36.1} & 40.4 \\

    SPAR-8B
        & 41.1 & -- & -- & -- & --
        & -- & -- & -- & -- \\

    \makecell[l]{VG-LLM\\(Qwen2.5-VL-3B)}
        & \textbf{47.3}
        & \textbf{66.0}
        & \textbf{37.8}
        & 55.2
        & \textbf{59.2}
        & \textbf{44.6}
        & 45.6
        & 33.5
        & 36.4 \\

    \rowcolor{OursBlue}
    \textbf{\makecell[l]{\OurModel\\(Qwen2.5-VL-3B)}}
        & 45.6
        & 65.4
        & 37.7
        & 55.8
        & 54.2
        & 41.8
        & \textbf{45.8}
        & 34.5
        & 29.5 \\

    \bottomrule
    \end{tabular}
    }
    \vspace{-7px}
    \caption{\textbf{Results on VSI-Bench.}
    Comparison with current MLLMs across numerical
    and multiple-choice spatial reasoning tasks. The best result in each column is shown in bold, and our method is highlighted in blue.}
    \label{tab:vsibench}
\end{table}

\subsection{Spatial Reasoning}
\label{subsec:spatial_understanding}

\noindent\textbf{Settings}. We evaluate on two spatial reasoning. For spatial reasoning, CV-Bench~\cite{tong2024cambrian} assesses 2D relations (counting and relative position) and 3D metric understanding (depth and distance) from single images; and VSI-Bench~\cite{yang2025thinking} evaluates video-based object counting, distance estimation, object and room size estimation, relative direction, route planning, and appearance ordering. 

\paragraph{Comparable methods.}
We compare MoVE-MLLM with two groups of open-source models: (1)~\emph{general-purpose MLLMs} (\emph{e.g.}, LLaVA-NeXT-Video-72B and LLaVA-OneVision-72B )~\cite{llava_onevision,liu2023visual,tong2024cambrian,zhang2024llavavideo}; and (2)~\emph{spatial-enhanced models}, including SAT-LLaVA-Video-7B~\cite{ray2025sat}, SPAR-8B~\cite{huang2023embodied}, and VG-LLM~\cite{zheng2025vgllm}. In particular, VG-LLM and MoVE-MLLM both use Qwen2.5-VL-3B as the backbone, enabling a direct comparison between fixed geometry-enhanced representations and our adaptive multi-expert fusion. Moreover, MoVE-MLLM uses a substantially smaller backbone than most general-purpose baselines.

\begin{table}[t]
\vspace{-0.3cm}
\centering
\scriptsize
\setlength{\tabcolsep}{4pt}
\renewcommand{\arraystretch}{1.03}
\setlength{\abovecaptionskip}{4pt}
\setlength{\belowcaptionskip}{0pt}

\begin{tabularx}{\columnwidth}{
    @{}
    >{\raggedright\arraybackslash}X
    >{\centering\arraybackslash}p{0.15\columnwidth}
    >{\centering\arraybackslash}p{0.15\columnwidth}
    >{\centering\arraybackslash}p{0.16\columnwidth}
    @{}
}
\toprule

\textbf{Model}
    & \textbf{2D (\%)}
    & \textbf{3D (\%)}
    & \textbf{Avg. (\%)} \\

\midrule

Mini-Gemini-HD-34B
    & 71.5 & 79.2 & 75.4 \\

LLaVA-NeXT-34B
    & 73.0 & 74.8 & 73.9 \\

Cambrian-1-34B
    & \textbf{74.0} & 79.7 & 76.9 \\

SAT-LLaVA-Video-7B
    & 73.0 & 83.8 & 78.4 \\

SPAR-8B
    & 72.3 & \textbf{89.1} & \textbf{80.7} \\

VG-LLM-4B
    & 71.3 & 87.7 & 79.5 \\

\rowcolor{OursBlue}
\textbf{\makecell[l]{
    MoVE-MLLM
    (Qwen2.5-VL-3B)}}
    & 73.2
    & \textbf{89.1}
    & \textbf{81.2} \\

\bottomrule
\end{tabularx}

\caption{\textbf{Comparison with open-source methods on CV-Bench.}
The best result in each column is shown in bold.}
\label{tab:cvbench}
\end{table}

\paragraph{Results on Spatial Reasoning Tasks}
As shown in \Cref{tab:vsibench}, MoVE-MLLM achieves a 45.6 average on VSI-Bench, a +4.7-point improvement over the strongest general-purpose baseline, LLaVA-NeXT-Video-72B, despite using a 3B backbone. Although VG-LLM-3B remains stronger overall, MoVE-MLLM yields gains of +0.6, +0.2, and +1.0 points on object size, relative direction, and route planning, respectively. On CV-Bench~\Cref{tab:cvbench}, MoVE-MLLM achieves 73.2\% on 2D tasks, 89.1\% on 3D tasks, and the best average of 81.2\%, corresponding to improvements of +1.9, +1.4, and +1.7 points over VG-LLM-4B. These results demonstrate strong and balanced spatial reasoning through adaptive visual expert integration.
\begin{figure*}[t]
    \centering
    \includegraphics[width=0.99\textwidth]{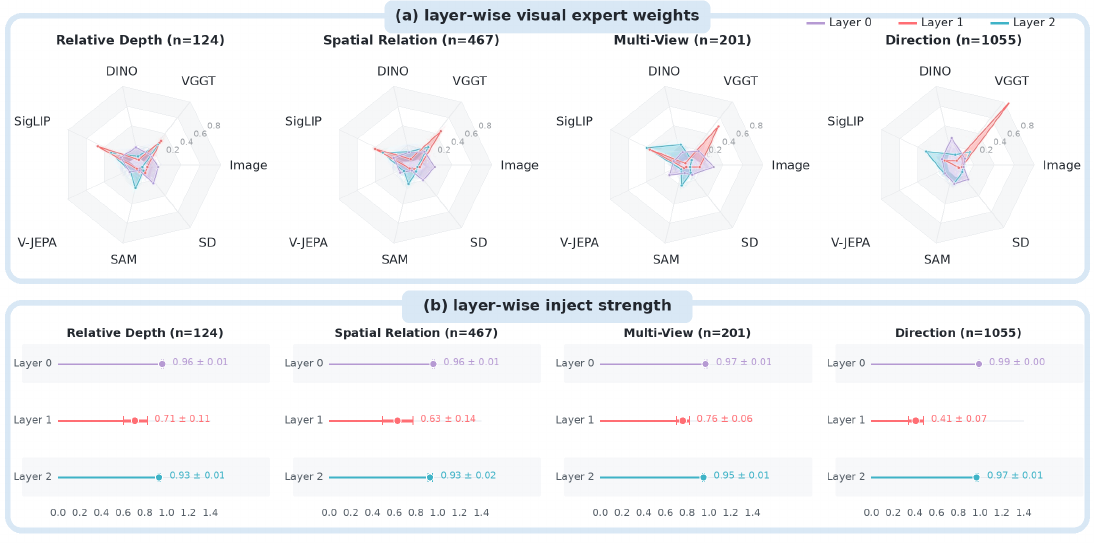}
    \vspace{-0.4cm}
   \caption{Per-category analysis of dynamic expert routing.
\textbf{(a)} Expert preferences vary across tasks and LLM layers, with \emph{Direction} favoring VGGT and \emph{Multi-View} emphasizing VGGT and SigLIP at Layer~1.
\textbf{(b)} Injection strengths remain high at Layers~0 and~2 (>0.93) but vary across tasks at Layer~1, highlighting adaptive visual integration.}
     
    \label{fig:dynamic_analysis}
    \vspace{-0.3cm}
\end{figure*}
\subsection{Key Findings}\label{subsec:key_findings}

\paragraph{Beyond Scaling the Language Backbone.}
{{The improvements on both tasks are achieved without increasing the language backbone capacity. While scaling VG-LLM~\cite{zheng2025vgllm} from 3B to 7B provides moderate gains, our 3B model achieves substantially stronger performance by incorporating complementary visual priors. It suggests that the quality and diversity of visual representations can be a critical factor in 3D spatial understanding, beyond the capacity of the language model itself.

\paragraph{Analysis of Dynamic Expert Selection}
Here we analyze the learned routing behavior by visualizing the average expert weights and injection strengths across four representative sub-task categories in \Cref{fig:dynamic_analysis}. 
At Layer 1, Direction strongly favors VGGT but has the lowest injection strength (0.41), suggesting that geometry provides a targeted corrective cue rather than dominating the overall reasoning process. In contrast, Multi-View jointly emphasizes VGGT and SigLIP with a substantially stronger gate (0.76), indicating that cross-view reasoning requires active fusion of geometric and semantic evidence. Relative Depth and Spatial Relation exhibit more distributed expert preferences with intermediate gate strengths. Meanwhile, Layers 0 and 2 maintain strengths above 0.93 and use broader mixtures of 2D semantic and object-centric experts. Thus, geometry is selectively useful for specific intermediate computations, whereas 2D priors appear to carry a larger share of the overall injected visual evidence.

\begin{table}[t]
\centering
\vspace{-10px}
\small
\setlength{\tabcolsep}{5pt}
\renewcommand{\arraystretch}{1.08}
\begin{tabular*}{\columnwidth}{
    @{\extracolsep{\fill}}lrrr@{}
}
\toprule
Variant & P $\uparrow$ & R $\uparrow$ & F1 $\uparrow$ \\
\midrule
VG-LLM                     & 41.7 & 35.7 & 38.2 \\
\quad + Inject at $[0,1,2]$         & 42.7 & 39.8 & 41.0 \\
\quad + All experts (dense)& 45.8 & 45.0 & 45.2 \\

\midrule
\multicolumn{4}{@{}l}{\textit{Expert removal}} \\[2pt]
w/o VGGT                   & 42.7 & 40.6 & 41.3 \\
w/o DINOv2                 & 44.2   & 41.7   & 42.6   \\
w/o SigLIP2                & 43.8   & 40.9   & 42.0   \\
w/o V-JEPA                 & 45.2   & 42.7   & 43.6   \\
w/o SAM                    & 45.3 & 42.8 & 43.8 \\
w/o Stable Diffusion       & 44.9   & 42.1   & 43.1   \\

\midrule
\multicolumn{4}{@{}l}{\textit{Routing and injection}} \\[2pt]
Top-1 routing              & 42.3 & 40.8 & 41.0 \\
Top-2 routing              & 42.9 & 40.9 & 41.6 \\
w/o Balance loss           & 45.6 & 44.0 & 44.4 \\
Injection at $[10,19,29]$   & 40.5   & 38.6   &  39.2  \\

\midrule
\rowcolor{OursBlue}
\textbf{MoVE-LLM (Ours)}
& \textbf{47.0} & \textbf{46.0} & \textbf{46.2} \\
\bottomrule
\end{tabular*}

\vspace{-5pt}
\caption{\textbf{Ablation on ScanNet with 4 frames.}
Precision (P), recall (R), and F1 (\%) are evaluated
over 20 classes at 3D IoU $0.25$. All variants modify the full model unless otherwise stated.}
\label{tab:ablation_study}
\vspace{-0.4cm}
\end{table}
\subsection{Ablation Study}\label{subsec:ablation}
We conduct ablation studies on ScanNet under the 4-frame setting to investigate the contributions of three key components: 1) injection and softmax; 2) visual experts; 3) sparse expert routing; and 4) layer-wise feature injection. The results are shown in Table~\ref{tab:ablation_study}.
\vspace{-2px}
\paragraph{Inject and Softmax.}
We first examine the effectiveness of multi-layer feature injection and selective expert fusion. Introducing feature inject~\cite{meng2024deepstack} to VG-LLM a t the same selective layers in LLM~\cite{zheng2025vgllm} improves F1 from 38.2\% to 41.0\%, highlighting the importance of injecting visual representations at multiple LLM layers. Compared with dense softmax fusion, which incorporates all visual experts, our selective mechanism further improves F1 from 45.2\% to 46.2\%.
This suggests that selectively integrating relevant visual experts is more effective than indiscriminately combining all representations, as not every expert is equally informative for a given input.

\paragraph{Visual Experts.}
Removing any individual visual expert leads to performance degradation to varying degrees, demonstrating the contribution of each selected visual prior.
In particular, excluding VGGT~\cite{wang2025vggt} results in a 4.9-point F1 drop, while removing non-geometric experts such as SigLIP2~\cite{tschannen2025siglip2}, DINOv2~\cite{oquab2024dinov2}, and SAM~\cite{Kirillov2023SegmentA} also leads to notable decreases of 4.2, 3.6, and 2.4 points, respectively.
These results suggest that, beyond geometric representations, semantic and object-centric visual priors provide complementary information that contributes to 3D spatial understanding and reasoning.

\paragraph{Sparse Expert Routing.} 
We investigate the effect of expert selection by varying the number of activated experts and removing the load-balancing objective. Reducing Top-3 routing to Top-1 or Top-2 decreases F1 from 46.2\% to 41.0\% and 41.6\%, respectively, indicating the benefit of combining multiple relevant experts. Removing the load-balancing loss further reduces F1 to 44.4\%, suggesting that balanced expert utilization contributes to effective fusion.

\paragraph{Layer-wise Feature Injection.}
We further investigate the effect of injection placement by comparing early and deeper decoder layers. This analysis examines whether complementary visual representations are more effectively integrated at different stages of language processing.

\section{Conclusion}

In this work, we introduced \OurModel, a framework for adaptive
selection and integration of complementary visual priors for
spatial understanding and reasoning.
Through layer-wise sparse routing and spatially preserved
feature injection, \OurModel moves beyond fixed geometric
representations.
Experiments demonstrate improvements over geometry-enhanced
MLLMs, while routing analyses reveal task- and layer-dependent
expert preferences.
Despite these gains, our framework still evaluates all experts
before routing and relies on a fixed expert pool, predefined
layer correspondences, and image-level routing.
Future work will explore more efficient expert activation,
adaptive layer alignment, and finer-grained spatial routing.

\clearpage
\section*{LLM Usage Statement}
Large language models were used to assist with language editing, manuscript organization, LaTeX preparation, code development and debugging, and exploratory analysis of experimental logs. They also assisted in checking consistency between the method description and the implementation. The authors take full responsibility for the final manuscript, methodological choices, and reported results.

{
    \small
    \bibliographystyle{ieeenat_fullname}
    \bibliography{main}
}

\clearpage
\setcounter{page}{1}
\setcounter{figure}{0}
\setcounter{table}{0}
\renewcommand{\thefigure}{A\arabic{figure}}
\renewcommand{\thetable}{A\arabic{table}}
\maketitlesupplementary
\appendix

\section{Additional Experimental Details}\label{add_exp_details}

\subsection{Training Details}

\paragraph{The Details of Visual Experts Pool.} Our visual expert pool consists of seven complementary encoders covering semantic, geometric, temporal, segmentation, and generative visual representations. Specifically, we use the native vision encoder of Qwen2.5-VL~\cite{qwen2_5_vl}, VGGT-1B~\cite{wang2025vggt} for multi-view geometry, DINOv2-Large~\cite{oquab2024dinov2} and SigLIP2-SO400M~\cite{tschannen2025siglip2} for semantic visual features, V-JEPA~\cite{bardes2023v} ViT-H/16 for temporal representations, SAM~\cite{DBLP:conf/iclr/RaviGHHR0KRRGMP25} ViT-H/16 for segmentation-aware features, and the U-Net of Stable Diffusion~2.1 for generative features~\cite{DBLP:journals/corr/abs-2311-15127}. All auxiliary expert backbones are initialized from pretrained checkpoints and kept frozen during training; lightweight feature projectors and the expert-routing modules are optimized. \Cref{tab:visual_experts} summarizes their configurations. Parameter counts are approximate and exclude the task-specific projection layers.

\begin{table}[!t]
    \centering
    \small
    \setlength{\tabcolsep}{4pt}
    \resizebox{\linewidth}{!}{
    \begin{tabular}{l l l r}
        \toprule
        \textbf{Expert} & \textbf{Model / Version} &
        \textbf{Architecture} & \textbf{Parameters} \\
        \midrule
        Image      & Qwen2.5-VL-3B-Instruct vision encoder
                   & Native ViT                  & $\sim$0.7B \\
        Geometry   & VGGT-1B
                   & DINOv2 ViT-L/14 + alternating transformer
                   & $\sim$1.0B \\
        Semantic   & DINOv2-Large
                   & ViT-L/14                    & $\sim$304M \\
        Semantic   & SigLIP2-SO400M-Patch16-512
                   & ViT-SO400M/16               & $\sim$400M \\
        Temporal   & V-JEPA ViT-H/16-384
                   & ViT-H/16, 32 layers         & $\sim$630M \\
        Segmentation & SAM ViT-H/16
                   & ViT-H/16, 32 layers         & $\sim$630M \\
        Generative & Stable Diffusion 2.1
                   & Latent-diffusion U-Net       & $\sim$865M \\
        \bottomrule
    \end{tabular}}
    \caption{Configuration of the visual experts used in VG-LLM. 
    Parameter counts are approximate. ``Native'' denotes the visual encoder
    inherited from the Qwen2.5-VL-3B-Instruct backbone.}
    \label{tab:visual_experts}
\end{table}

\paragraph{Training Data Description.} We train separate models for 3D scene understanding and spatial reasoning. The composition of the two training sets is summarized in \Cref{tab:appendix_training_data}. For 3D scene understanding, we combine three task-specific datasets: ScanRefer~\cite{chen2020scanrefer} for 3D visual grounding, Scan2Cap~\cite{scan2cap} for 3D dense captioning, and a 3D video object-detection dataset curated from EmbodiedScan~\cite{huang2023embodied}. For spatial-reasoning instruction tuning, we combine a 234K-example subset of SPAR-7M~\cite{huang2023embodied} with approximately 63K examples from the LLaVA-Hound split of LLaVA-Video-178K~\cite{zhang2024llavavid}, resulting in approximately 297K training examples. The navigation subset of SPAR-7M is excluded. Unless otherwise specified, the standard training splits of these datasets are used.

\begin{table}[!t]
    \centering
    \small
    \setlength{\tabcolsep}{4pt}
    
    \resizebox{\linewidth}{!}{
    \begin{tabular}{l l l r l}
        \toprule
        \textbf{Training setting} &
        \textbf{Dataset} &
        \textbf{Task} &
        \textbf{\# Samples} &
        \textbf{Data processing} \\
        \midrule
        \multirow{3}{*}{3D scene understanding}
        & ScanRefer
        & 3D visual grounding
        & 64,783
        & 24 uniformly sampled frames per scene \\
        & Scan2Cap
        & 3D dense captioning
        & 36,665
        & 16 uniformly sampled frames; Mask3D proposals \\
        & EmbodiedScan subset
        & 3D video object detection
        & 144,164
        & Consecutive frames sampled at 1 FPS \\
        \midrule
        \multirow{2}{*}{Spatial reasoning}
        & SPAR-7M subset
        & Multi-view spatial reasoning
        & 234,277
        & 234K examples (3\%); navigation data excluded \\
        & LLaVA-Video-178K
        & General video instruction tuning
        & 63,750
        & LLaVA-Hound split; 4--8 frames at 2 FPS \\
        \bottomrule
    \end{tabular}}
    \caption{Datasets used to train the 3D scene understanding and spatial reasoning tasks.}
    \label{tab:appendix_training_data}
\end{table}

\paragraph{Training Hyperparameters.} We train all models for a single epoch using AdamW~\cite{loshchilov2017adamw} with cosine learning rate scheduling and a 3\% warmup period. The LLM backbone is trained with a learning rate of $1{\times}10^{-5}$ for spatial reasoning and $2{\times}10^{-5}$ for 3D scene understanding, while the merger projections use $1{\times}10^{-5}$ and the vision tower uses $1{\times}10^{-6}$. All frozen visual experts remain fixed throughout training; only the MoE gating parameters, merger projections, and the LLM backbone are updated. We use DeepSpeed ZeRO-2 with activation checkpointing in BF16 precision on 4$\times$A100 80GB GPUs. The spatial reasoning model uses a total batch size of 64 with $\sim$298K training samples, while the 3D model uses a batch size of 16 with $\sim$246K samples. Full details are provided in \Cref{tab:training_hyperparams}.

\begin{table}[!ht]
\centering
\resizebox{\linewidth}{!}{
\begin{tabular}{lcc}
\toprule
\textbf{Hyperparameter} & \textbf{SR (3B)} & \textbf{3D (3B)} \\
\midrule
\multicolumn{3}{l}{\emph{Model}} \\
LLM Backbone & Qwen2.5-VL-3B-Instruct & Qwen2.5-VL-3B-Instruct \\
Geometry Encoder & VGGT-1B & VGGT-1B \\
Visual Experts & DINOv2-L, SigLIP2, V-JEPA-H, SAM-H, SD-2.1 & DINOv2-L, SigLIP2, V-JEPA-H, SAM-H, SD-2.1 \\
MoE Routing & Top-3 softmax + balance loss & Top-3 softmax + balance loss \\
\midrule
\multicolumn{3}{l}{\emph{Data}} \\
Training Data & SPAR-234K + LLaVA-Hound-64K & Scan2Cap + ScanRefer + ScanNet-Det \\
Total Samples & $\sim$298K & $\sim$246K \\
\midrule
\multicolumn{3}{l}{\emph{Optimization}} \\
Optimizer & AdamW & AdamW \\
LLM Learning Rate & $1 \times 10^{-5}$ & $2 \times 10^{-5}$ \\
Projector Learning Rate & $1 \times 10^{-5}$ & $1 \times 10^{-5}$ \\
Vision Tower Learning Rate & $1 \times 10^{-6}$ & $1 \times 10^{-6}$ \\
LR Scheduler & Cosine & Cosine \\
Warmup Ratio & 0.03 & 0.03 \\
Weight Decay & 0.01 & 0.01 \\
Epochs & 1 & 1 \\
Total Batch Size & 64 & 16 \\
Precision & BF16 & BF16 \\
DeepSpeed Stage & ZeRO-2 & ZeRO-2 \\
Gradient Checkpointing & \checkmark & \checkmark \\
\midrule
\multicolumn{3}{l}{\emph{Input Processing}} \\
Max Sequence Length & 12,800 & 12,800 \\
Max Image Pixels & $576 \times 28^2$ & $576 \times 28^2$ \\
Min Image Pixels & $16 \times 28^2$ & $16 \times 28^2$ \\
Video Max Frames & 8 & 8 \\
Video Min Frames & 4 & 4 \\
Frames per Scene (3D data) & -- & 4--32 \\
\midrule
\multicolumn{3}{l}{\emph{Trainable Components}} \\
LLM Backbone & \checkmark & \checkmark \\
Vision Encoder (Qwen2.5-VL) & \ding{55} & \ding{55} \\
MLP Projector & \ding{55} & \ding{55} \\
MoE Gate + Skip Gate & \checkmark & \checkmark \\
Merger Projections & \checkmark & \checkmark \\
Frozen Visual Experts & \ding{55} & \ding{55} \\
\midrule
\multicolumn{3}{l}{\emph{Hardware}} \\
GPUs & 4$\times$ A100 80GB & 4$\times$ A100 80GB \\
\bottomrule
\end{tabular}
}
\caption{Training hyperparameters for Spatial Reasoning (SR) and 3D Scene Understanding (3D) tasks.}
\label{tab:training_hyperparams}
\end{table}

\paragraph{Layer Selection and Injection Strategy.}
Following the DeepStack~\cite{meng2024deepstack} strategy, which progressively injects visual features from shallow to deep to the  early-layer of the LLM. Specifically, DeepStack demonstrates that the early decoder layers of an LLM function analogously to an encoder, efficiently handling initial visual information integration through residual additions, while the deeper layers perform plain sequence modeling for reasoning. Their ablation study (Sec.~4.3) shows that injecting visual tokens within the first quarter of the LLM decoder yields the best performance, and that ``inserting them beyond the midpoint leads to a significant performance drop.'' Based on this finding, we inject our multi-expert features after the first three LLM decoder layers (layers 0, 1, and 2 out of 36 total for the 3B model), well within the early encoding phase.

For each injection layer, the corresponding intermediate features are extracted from proportionally aligned depths of each frozen visual expert. Taking the Qwen2.5-VL vision encoder's deepstack anchor layers $\{7, 14, 21\}$ (out of 32 total) as reference, we map each expert to equivalent relative depths within its own architecture, as shown in \Cref{tab:layer_selection}. This proportional mapping ensures that shallow expert features (capturing low-level textures and edges) are injected at the shallowest LLM layer, mid-level features (capturing parts and objects) at the middle injection point, and deep features (capturing high-level semantics) at the deepest injection point, preserving the natural hierarchy of visual abstraction. All details are shown in \Cref{tab:layer_selection}.

\begin{table}[h]
\centering
\resizebox{\columnwidth}{!}{
\begin{tabular}{lcccc}
\toprule
\textbf{Visual Expert} & \textbf{Architecture} & \textbf{Total Layers} & \textbf{Extracted Layers} & \textbf{Feature Dim} \\
\midrule
\multicolumn{5}{l}{\emph{Anchor (from geometry encoder)}} \\
Qwen2.5-VL ViT + VGGT & ViT / DPT & 32 / 24 & \{7, 14, 21\} & 1,536 / 2,048 \\
\midrule
\multicolumn{5}{l}{\emph{Frozen visual experts}} \\
DINOv2-Large        & ViT-L/14  & 24 & \{5, 10, 15\}  & 1,024 \\
SigLIP2-SO400M      & ViT-SO/16 & 27 & \{5, 11, 17\}  & 1,152 \\
V-JEPA-Huge         & ViT-H/16  & 32 & \{7, 14, 21\}  & 1,280 \\
SAM-Huge            & ViT-H/16  & 32 & \{7, 14, 21\}  & 256 \\
Stable Diffusion 2.1 & U-Net    & 9 blocks & \{down\_1, down\_3, up\_0\} & varies \\
\midrule
\multicolumn{5}{l}{\emph{LLM injection points}} \\
Qwen2.5-VL LLM (3B) & Decoder   & 36 & \{0, 1, 2\}  & 2,048 \\
\bottomrule
\end{tabular}
}
\caption{Layer selection for each visual expert. Extraction layers are proportionally mapped from the anchor positions $\{7, 14, 21\}$ of the 32-layer Qwen2.5-VL vision encoder. Expert features at each depth are injected into the corresponding early LLM decoder layer (0, 1, or 2 out of 36).}
\label{tab:layer_selection}
\end{table}

\subsection{Evaluation Details}
\label{sec:eval_details}
we evaluate all models using \texttt{lmms-eval}~\cite{lmms_eval2024,zhang2024lmmsevalrealitycheckevaluation} under a zero-shot setting.
We use greedy decoding without sampling, with the temperature set to zero. All experiments are conducted in BF16 precision using FlashAttention-2~\cite{dao2022flashattention}. Evaluation is distributed across two NVIDIA A100 80GB GPUs using data
parallelism provided by \texttt{accelerate}. \Cref{tab:evaluation_settings} summarizes the complete evaluation configuration.

\begin{table}[htbp]
    \centering
    
    \resizebox{\linewidth}{!}{
    \begin{tabular}{lc}
        \toprule
        \textbf{Setting} & \textbf{Value} \\
        \midrule
        \multicolumn{2}{l}{\emph{Inference Configuration}} \\
        Evaluation framework     & \texttt{lmms-eval}~\cite{lmms_eval2024} \\
        Evaluation setting       & Zero-shot (no in-context examples) \\
        Decoding strategy        & Greedy decoding \\
        Temperature              & 0 \\
        Top-$p$                  & 1.0 \\
        Number of beams          & 1 \\
        Sampling                 & Disabled \\
        Batch size per GPU       & 1 \\
        \midrule
        \multicolumn{2}{l}{\emph{Input Processing}} \\
        Maximum sequence length  & 12,800 tokens \\
        Maximum video frames     & 32 \\
        Max image pixels         & $576 \times 28^2$ (451,584) \\
        Min image pixels         & $16 \times 28^2$ (12,544) \\
        \midrule
        \multicolumn{2}{l}{\emph{Generation Limits}} \\
        Max new tokens (MC tasks)       & 16 \\
        Max new tokens (captioning)     & 100 \\
        Max new tokens (detection)      & 2,000 \\
        \midrule
        \multicolumn{2}{l}{\emph{Hardware \& Precision}} \\
        Numerical precision      & BF16 \\
        Attention implementation & FlashAttention-2 \\
        Multi-GPU strategy       & Data parallelism via \texttt{accelerate} \\
        GPUs (Spatial reasoning)  & 2$\times$ A100 80GB \\
        GPUs (3D understanding)   & 2$\times$ A100 80GB \\
        \midrule
        \multicolumn{2}{l}{\emph{Reproducibility}} \\
        Random seed              & 0 \\
        NumPy seed               & 1234 \\
        PyTorch seed             & 1234 \\
        Deterministic decoding   & \checkmark \\
        \bottomrule
    \end{tabular}
    }
    \caption{Evaluation settings used across all benchmarks.}
     \label{tab:evaluation_settings}
\end{table}

\subsection{Routing Weight Analysis}
\begin{figure*}[t]
    \centering
    \includegraphics[width=0.8\textwidth]{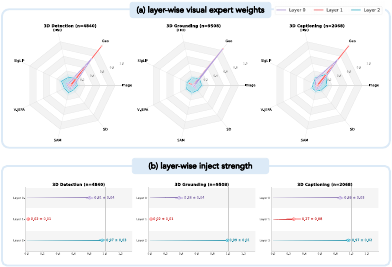}
    \caption{Additional analysis of dynamic expert routing. (a) Layer-wise routing weights. (b) Injection strength. Although the first two layers favor geometric priors for 3D scene understanding tasks, their injection strengths remain relatively low in the first layer and are nearly suppressed in the second. In contrast, the third layer assigns more balanced weights across experts and maintains an injection strength close to its maximum.}
    \label{fig:appnedix_3d_dynamic_analysis}
\end{figure*}
We provide additional routing weight analysis on 3D scene understanding tasks: 3D video object detection, visual grounding and dense captioning. \Cref{fig:appnedix_3d_dynamic_analysis} visualizes the expert routing weights and skip gate inject strength for these two tasks.

As shown in \Cref{fig:appnedix_3d_dynamic_analysis}, the first two layers assign higher routing weights to geometry-oriented experts. However, their contributions are moderated by the skip gate: the injection strength is relatively low in the first layer and nearly suppressed in the second. By contrast, the third layer distributes its routing weights more evenly among experts while maintaining an injection strength close to its maximum. This explains the significant improvements of MoVE-MLLM over simply stacking geometric priors in Tab. 5.

\section{More Qualitative Examples}

We provide qualitative examples of 3D dense captioning in \Cref{fig:scan2cap_pos_example}, 3D visual grounding in \Cref{fig:scanrefer_pos_example}, and multi-view 3D object detection results in \Cref{fig:scannet4_pos_example} and \Cref{fig:scannet6_pos_example}. For better clarity and to avoid clutter, we visualize three representative object categories for the 4- and 6-frame settings. 

\begin{figure*}[t]
    \centering
    \includegraphics[width=0.95\textwidth]{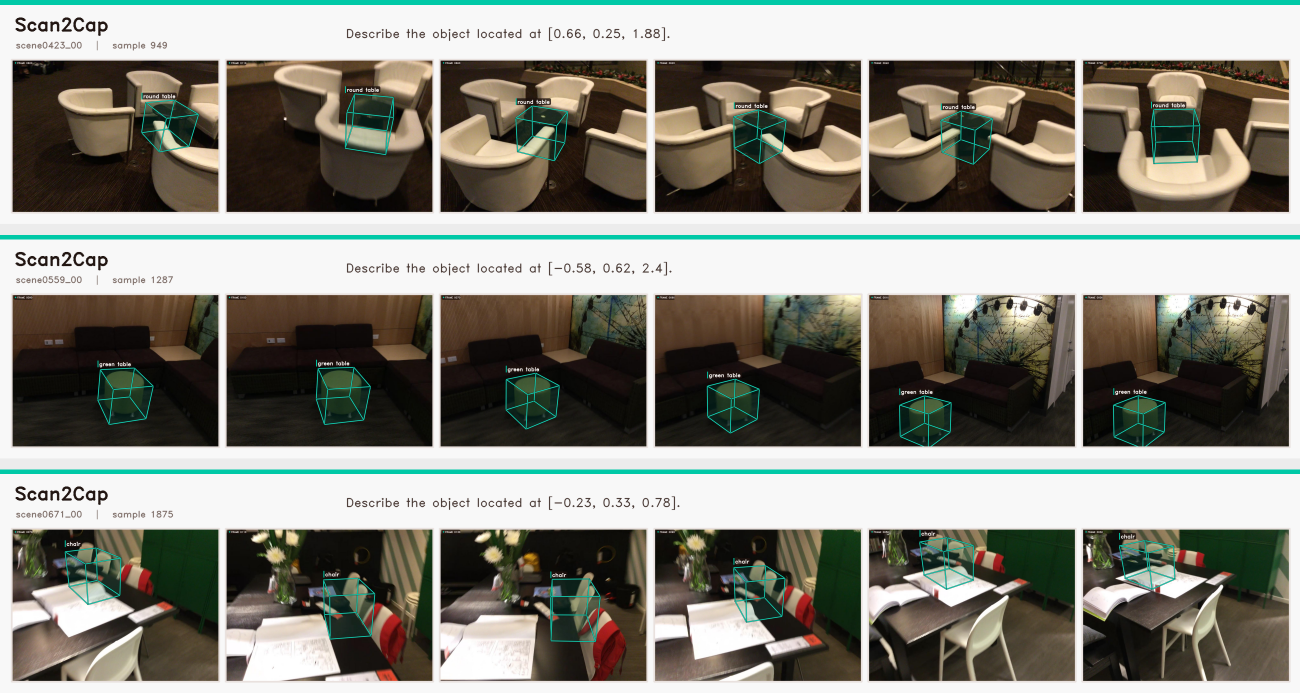}
    \caption{Qualitative examples of dense captioning on Scan2Cap.}
    \label{fig:scan2cap_pos_example}
\end{figure*}
\begin{figure*}[t]
    \centering
    \includegraphics[width=0.95\textwidth]{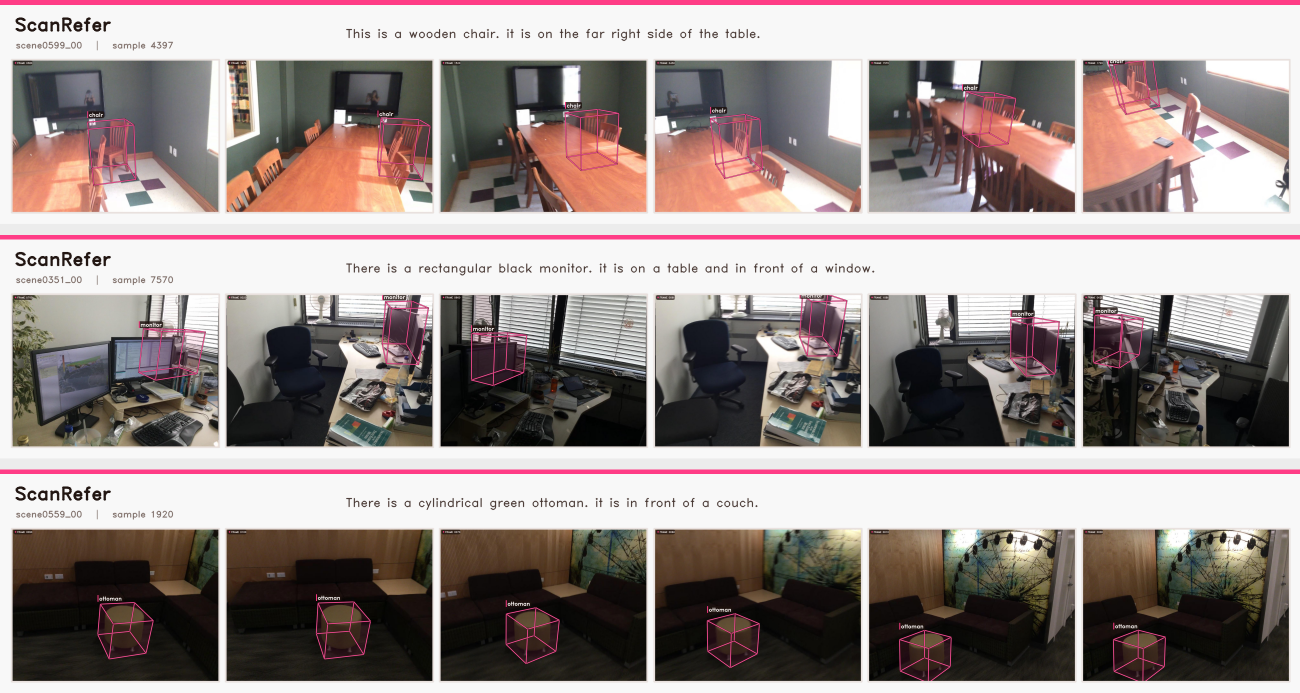}
    \caption{Qualitative examples of 3D visual grounding on ScanRefer.}
    \label{fig:scanrefer_pos_example}
\end{figure*}
\begin{figure*}[t]
    \centering
    \includegraphics[width=0.95\textwidth]{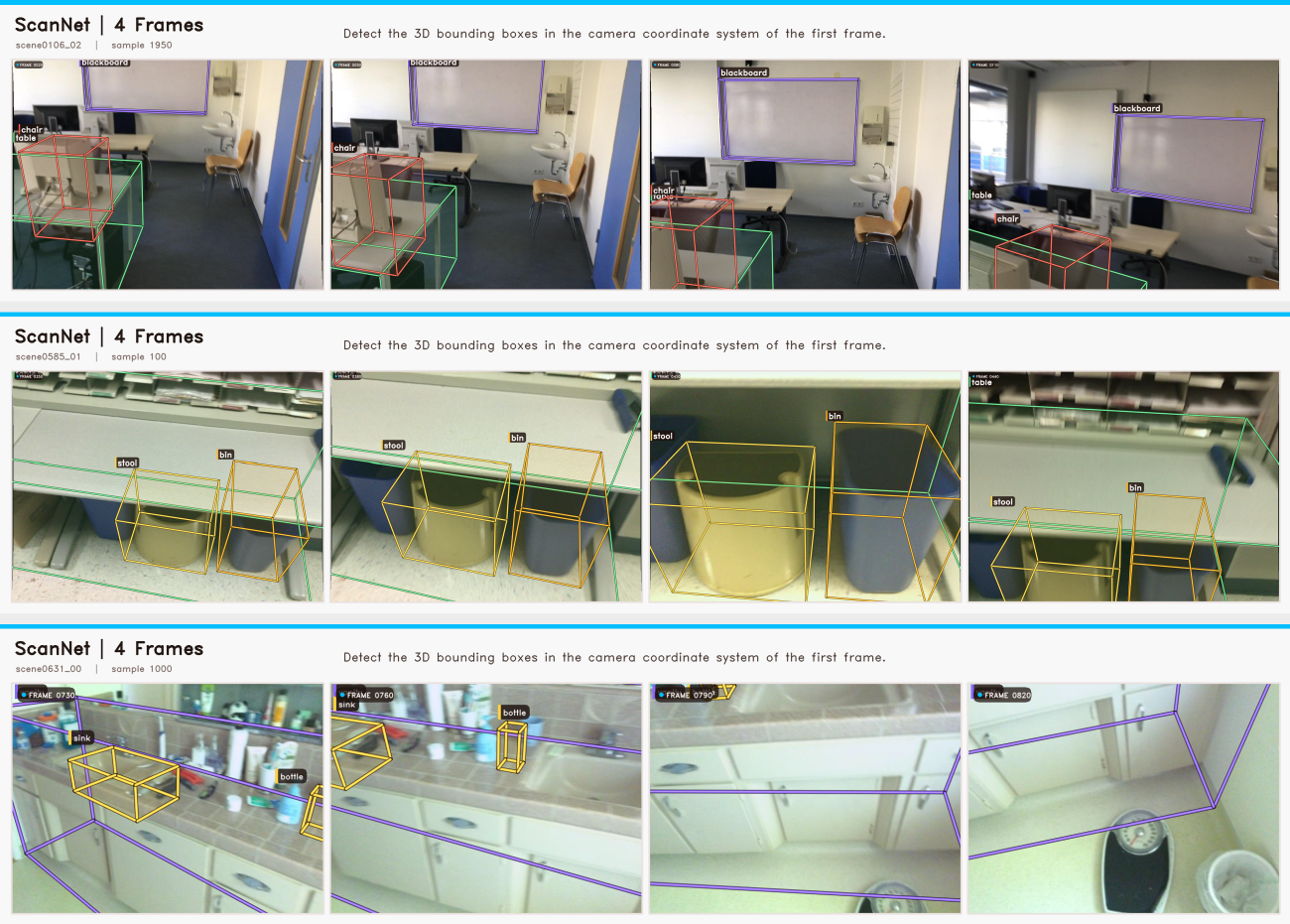}
    \caption{Qualitative examples of multi-view 3D object detection on ScanNet using 4 frames.}
    \label{fig:scannet4_pos_example}
\end{figure*}
\begin{figure*}[t]
    \centering
    \includegraphics[width=0.95\textwidth]{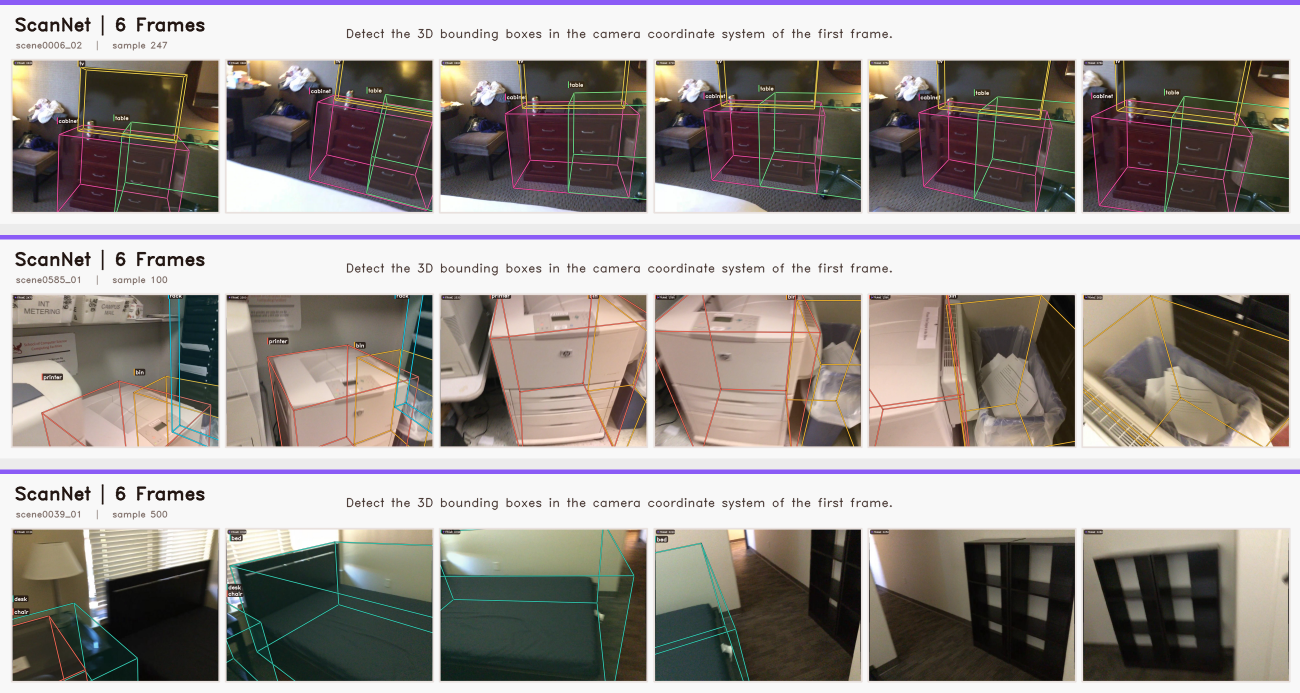}
    \caption{Qualitative examples of multi-view 3D object detection on ScanNet using 6 frames.}
    \label{fig:scannet6_pos_example}
\end{figure*}
\begin{figure*}[b]
    \centering
    \includegraphics[width=0.95\textwidth]{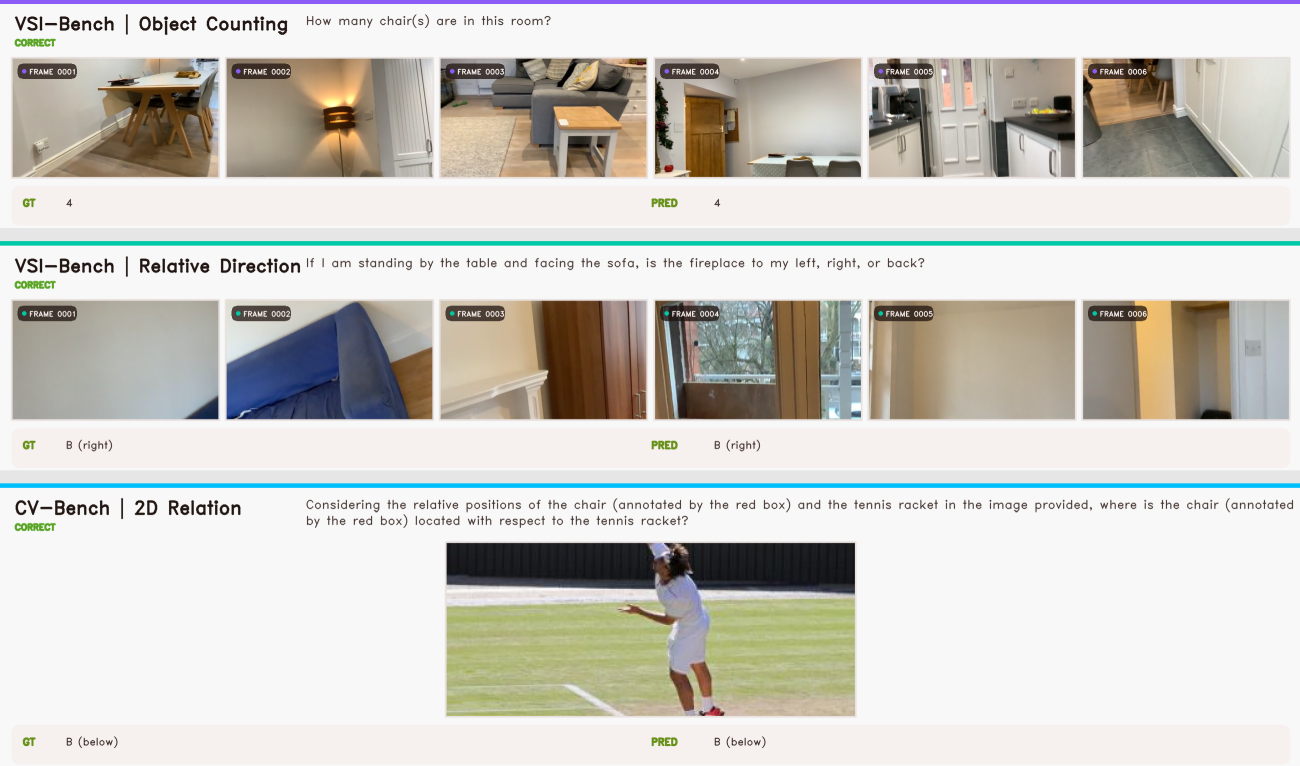}
    \caption{Qualitative examples of Spatial Reasoning on VSI-Bench and CV-Bench.}
    \label{fig:scanrefer_pos_example}
\end{figure*}
In addition, we also provide negative examples on 3D scene understanding and spatial reasoning in \Cref{fig:3d_negative_example} and \Cref{fig:sr_negative_example} respectively. 
\begin{figure*}[t]
    \centering
    \includegraphics[width=0.95\textwidth]{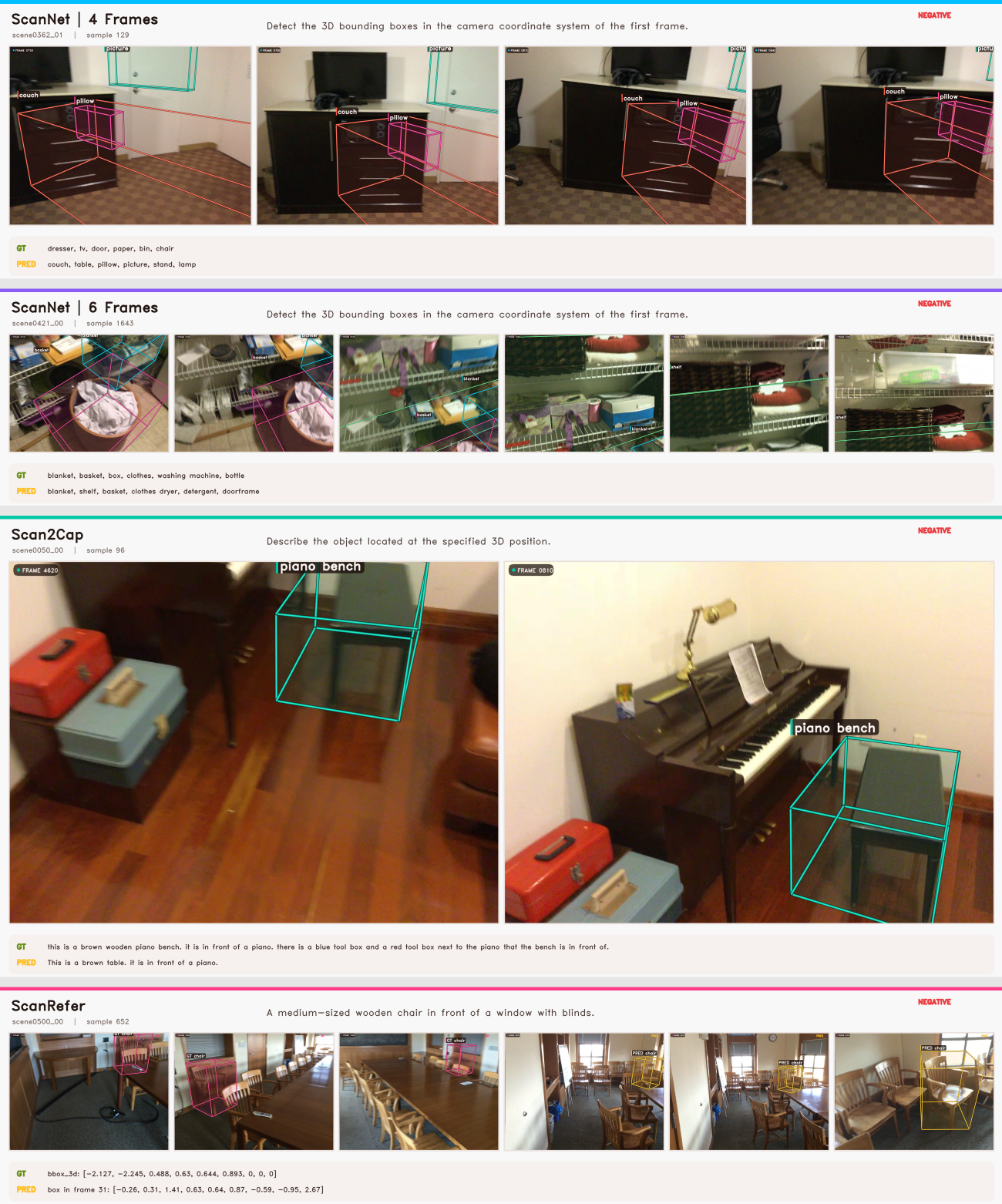}
    \caption{Negative examples of 3D scene understanding.}
    \label{fig:3d_negative_example}
\end{figure*}
\begin{figure*}[b]
    \centering
    \includegraphics[width=0.95\textwidth]{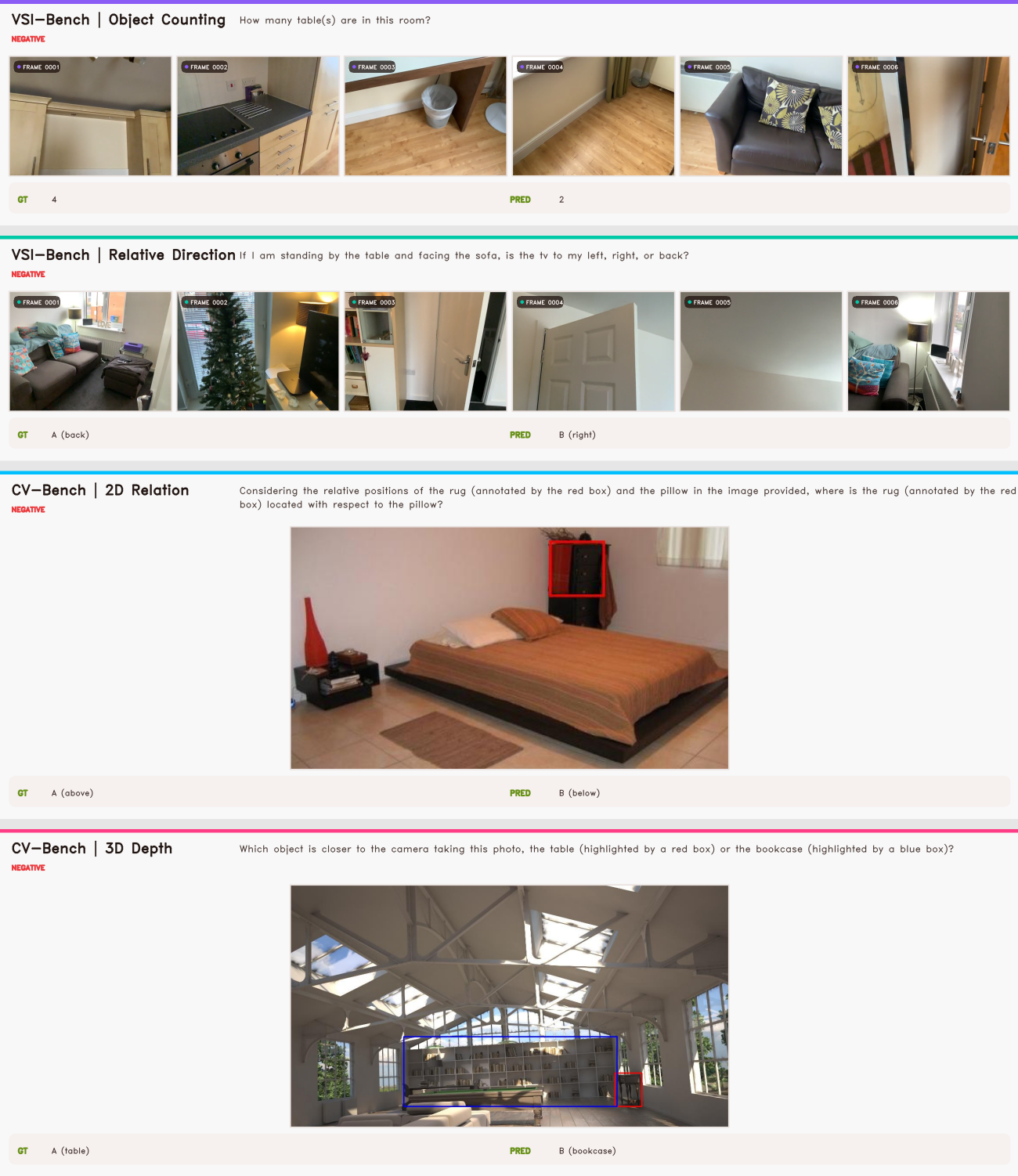}
    \caption{Negative examples of Spatial Reasoning.}
    \label{fig:sr_negative_example}
\end{figure*}

\end{document}